\documentclass[sigconf]{acmart}
\usepackage{listings}
\usepackage{color}
\usepackage{graphicx}

\begin{document}

\title{docslab: human-robot interaction through documentation}
\author{Scott C. Livingston}

\begin{abstract}
We present docslab, a framework for adding live access to robots via
websites. The main contribution is a TypeScript package that automatically
converts appropriately labeled HTML elements into code editors that can stream
video and send commands to remotely managed robots. Robots are wrapped and
served by hardshare, an open source project for sharing hardware with
properties useful for experimentation: isolation and replicability. To support
educators and HRI researchers who may not be familiar with web development
(HTML, JavaScript, React, etc.), we provide integrations of docslab with popular
documentation generators. In particular, docslab integrates with Sphinx, which is
widely used in the scientific Python and robotics communities.  For applications
that involve creating new graphical user interfaces, components from docslab can
be applied separately.  By simplifying remote access to robots in websites, we
believe that docslab will facilitate more HRI research.
\end{abstract}

\maketitle

\section{Introduction}

For many human-robot interaction (HRI) studies, two practical difficulties are
the high cost of hardware and the effort to bring humans to that hardware (or
conversely, effort to take hardware to the humans). Due to the first difficulty,
teams are often limited by funding cycles (e.g., by including the cost of robots
in a grant) or by the set of robots already available in the lab. Due to the
second difficulty, space must be reserved and accessible to the human subjects.
Furthermore, subjects and researchers must agree upon the time for the trial.

The Internet has the potential to lessen both of these difficulties. For the
past 30 years, academic groups have shared robots via the Internet for many
reasons, including to organize competitions, to make interactive mysteries, and
simply to observe what users will ask the robot to do
\cite{GoldbergSiegwart2001}. Some of these ran in batches, i.e., users would
provide the code they want to run and, later, would receive the resulting
recordings.  Some allowed live interaction, beginning with slow page refreshes
and evolving with Internet technologies and speeds to use secure WebSockets.
However, these efforts have always been limited in duration and scope. Each
deployment was built uniquely for their robot and intended application, and
remote users typically had to coordinate closely with the hosts, resulting in
software that cannot be reused by other labs.

With the goal of simplifying the process of sharing robots online, we present
\textit{docslab}: a framework for creating webpages and writing interactive
documents with connections to real robots.

\section{Related work}

To the best of our knowledge, this is the first general framework for easily
embedding robots into interactive webpage elements. However, there is prior work
on (1) web-accessible runtime environments and (2) robots that are shared with a
remote audience. For the former, modern cloud computing provides the ingredients
for creating short-lived, isolated virtual machines for running code directly
embedded in documentation, and examples of doing this can be found for the Go
and Rust programming languages \cite{godocs,rustdocs}.
For the latter, surveys and relevant work are described in
\cite{GoldbergSiegwart2001,SCLIV24}. There have also been commercial ventures to
make robot sharing platforms, including Let's Robot TV (now shutdown) and WebViz.

\section{Overview}

This section presents the main operations of docslab with several examples. The
core implementation is a TypeScript package that mounts on an HTML
\texttt{<div>} element with annotations (described below) and that contains a
\texttt{<code>} element. The intended context is a document that presents some
code snippet, such as to demonstrate a concept about robotics or to teach the
reader how to achieve a desired behavior on a given robot.
If the web browser does not allow JavaScript or the package cannot load, then
the code will still be visible as a styled, static part of the surrounding
document. In this case, there is an optional link, so users can be directed to
contact the authors or watch a video of the robot as a temporary remedy when
interactivity fails to start.

\begin{figure}
  \begin{center}
    \includegraphics[width=\columnwidth]{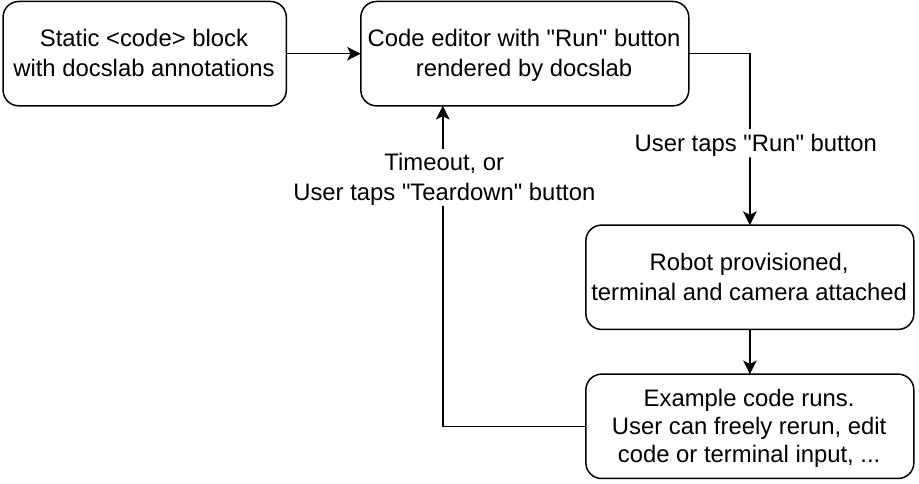}
  \end{center}
    \caption{Lifecycle of interactive code blocks. Error cases are not shown;
      e.g., if there is no Internet access, then no robot can be accessed, so a
      message about the service being unavailable will print if users tap the
      ``Run'' button.}
  \label{fig:overview-stages}
\end{figure}

If docslab loads successfully, then it converts \texttt{<div>} elements with the
``docslab'' class into interactive sandboxes. The overall flow is shown in
Figure~\ref{fig:overview-stages} and discussed through the following example. To
begin, consider the social robot Misty \cite{mistywebsite}. (A photograph of
Misty is shown in Figure~\ref{fig:example-components-misty} of the next
section.) Misty includes an API for sending commands like text-to-speech, head
motion, and reading sensors. We can create a webpage that illustrates how to
read the battery charge level of Misty by giving a snippet of Python code, as in
the following:

\begin{lstlisting}[upquote=true]
<!-- ... -->
<script defer src="docslab.all.js"></script>
<!-- ... -->
<div class="docslab" data-runenv="py" data-addons="mistyproxy" data-hardshareo="docslab" data-hardshareid="example-misty">
            <a href="https://github.com/rerobots/examples" target="_blank">Try it</a>
            <pre><code>"""
Output will have the form of

    charge: 99.0 %
    state: Charging
"""

import requests

res = requests.get("{{ MISTY_URL }}/api/battery")
assert res.ok
payload = res.json()

print(f"charge: {payload['result']['chargePercent']*100} %")
print("state:", payload['result']['state'])

print("proxy URL: {{ MISTY_URL }}")
  </code></pre>
  </div>
 </body>
</html>
\end{lstlisting}

\begin{figure}
  \begin{center}
    \includegraphics[width=\columnwidth]{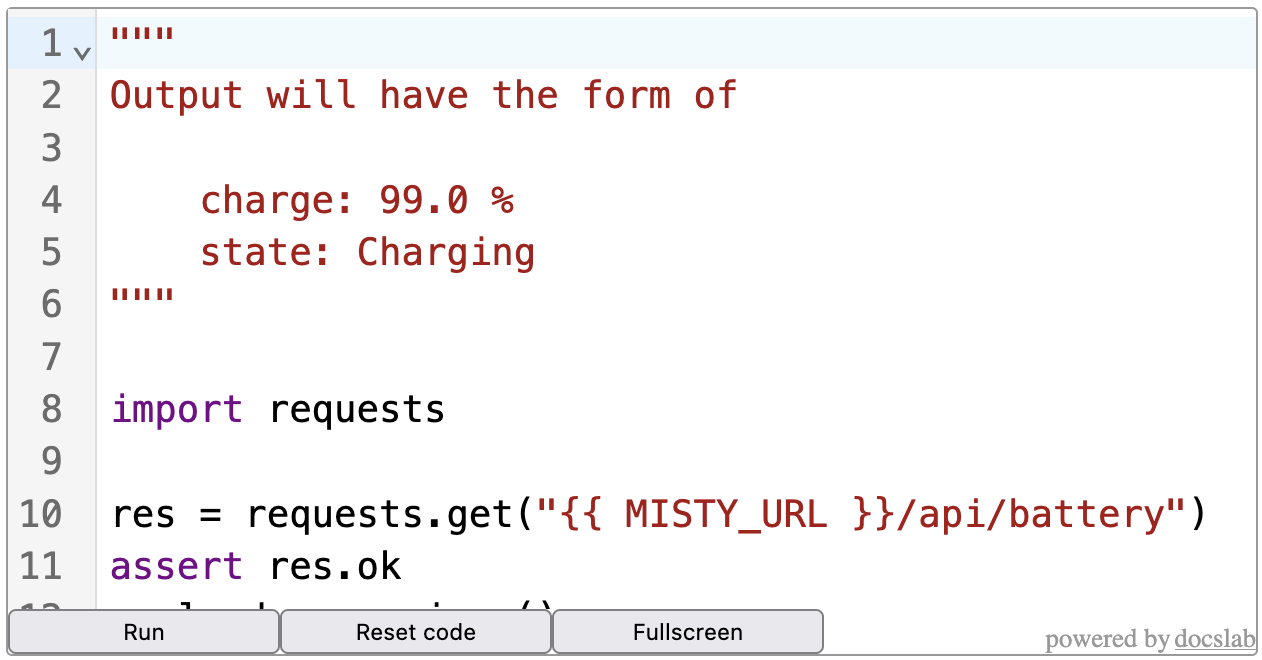}
  \end{center}
    \caption{Ready-to-run example created by docslab based on the HTML snippet
      in the text.}
  \label{fig:inactive-example}
\end{figure}

The result of mounting a docslab view on the above HTML \texttt{<div>} element
is shown in Figure~\ref{fig:inactive-example}. The code is now ready-to-run on a
real robot. Notice that the \texttt{<div>} element includes several
\texttt{data-} attributes. These specify an identifier to the kind of sandbox
that should be instantiated to run the code. On the server side, hardware access
is managed through \textit{hardshare}, which guarantees isolation (1 user at a
time) and replicability (robots are reset after each trial) \cite{SCLIV24}. Data
attributes in the \texttt{<div>} element also specify options like layout,
runtime (\texttt{``py''} for Python), and add-ons that simplify the code. The
\texttt{mistyproxy} add-on allows code to include a template variable
\texttt{MISTY\_URL} that is replaced with a randomized URL for sending commands
to the Misty robot.

When the user taps the ``Run'' button, docslab finds an available Misty robot,
starts a camera stream that displays the robot, and runs the example code,
printing output to a terminal. At this stage, the user is free to re-run the
code on the same robot, or try to modify it. Following the flow in
Figure~\ref{fig:overview-stages}, the instance ends after a fixed amount of
time, a configurable timeout that ensures fair access to the shared robot. If a
user navigates away from the page or taps the ``Teardown'' button, the instance
is terminated early.

Today, many documentation generators are available that convert simple markup
text into publication-quality documents. One of the most popular such languages
is Markdown, which is widely used in robotics research and practice, and which
includes a fence pattern (demarcated by
\mbox{\texttt{\`}\texttt{\`}\texttt{\`}}) to display code with syntax
highlighting. Using integrations included with docslab, these code blocks can be
made interactive by adding the keyword \texttt{docslab} to the opening line as
shown in the following example:

\begin{lstlisting}[upquote=true]
```cpp docslab
// hardshare: heliumdev/cubecell-draw-demo
// command: source .platformio/penv/bin/activate && cd m/cubecell-helium-us915-basic && pio run -t upload && pio device monitor
// destpath: m/cubecell-helium-us915-basic/src/main.cpp
// repoUrl: https://github.com/helium/longfi-platformio.git
// ---
#include "Arduino.h"

void setup()
{
    Serial.begin(115200);
}

void loop()
{
    delay(1000);
    Serial.println("Hola, mundo!");
}
```
\end{lstlisting}

Additional attributes for the sandbox are given through a special prefix
comment, as shown above the line with \mbox{\texttt{/}\texttt{/}\texttt{
  }\texttt{-}\texttt{-}\texttt{-}}. As in the HTML example earlier, these
attributes specify which robot is used, how the code should be run, etc.

Another popular language is reStructuredText, as used by the Sphinx
documentation generator. An integration is included, so adding an interactive
element is as easy as the following example:

\begin{lstlisting}[upquote=true]
.. docslab:: test/test
    :runenv: py
    :readonly:

    print("Hola, mundo!")
\end{lstlisting}

\pagebreak
\section{Usage notes}

\begin{figure}
  \begin{center}
    \includegraphics[width=\columnwidth]{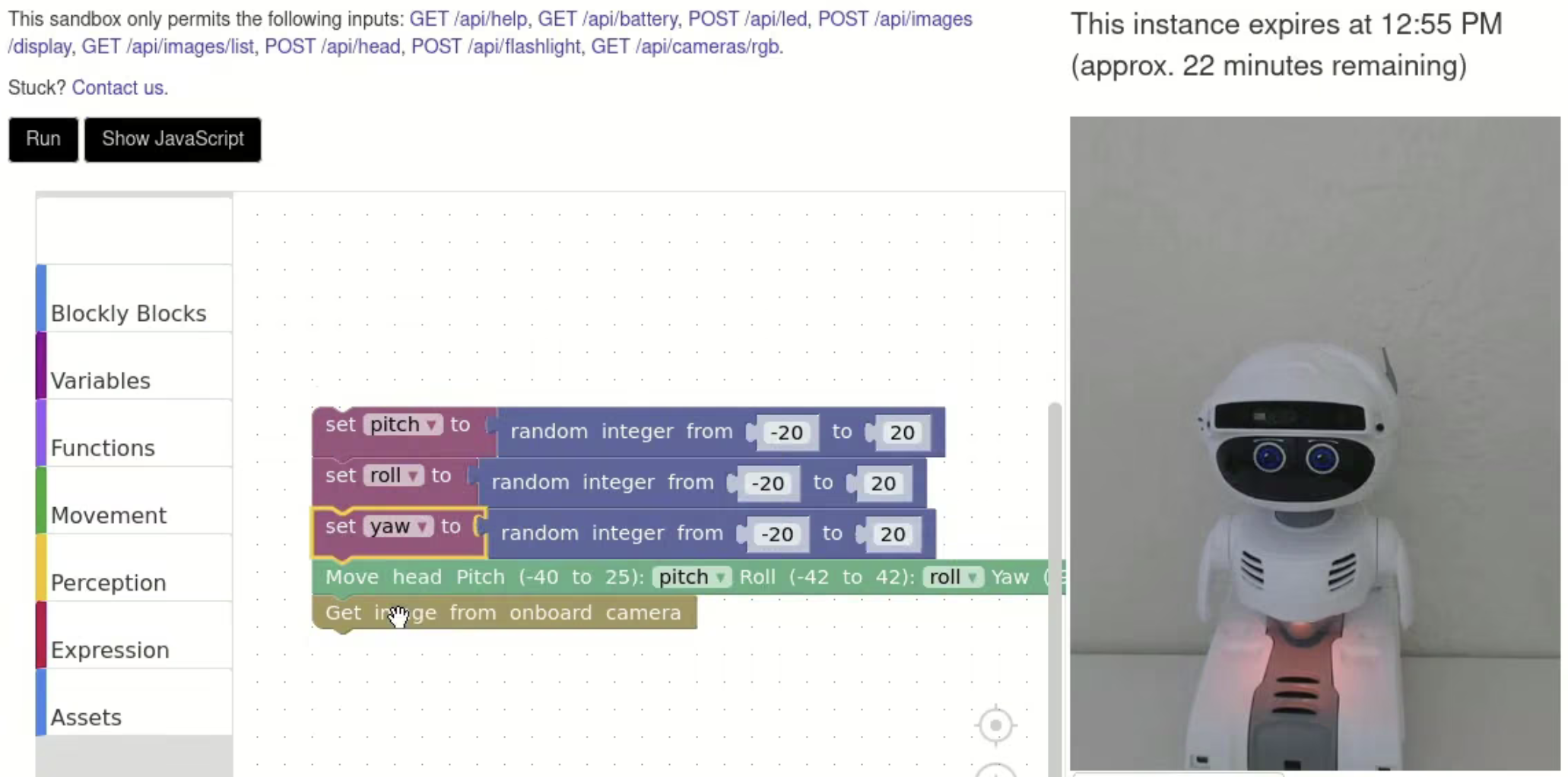}
  \end{center}
    \caption{Example of a Blockly-based programming app that uses the camera
      streaming component of docslab.}
  \label{fig:example-components-misty}
\end{figure}

Besides the main use case of authors writing documents with embedded robot
interaction, the components of docslab can be used independently in new
TypeScript-compatible applications. For example, the camera streaming function
of docslab was used to create a Blockly-based sandbox for the Misty robot, shown
in Figure~\ref{fig:example-components-misty}.

The project is open source and currently hosted at
\url{https://github.com/rerobots/docslab}. Live examples with real robots are available at
\url{https://docslab.org}.

In general, docslab treats each interactive element as an isolated sandbox for
working with a robot. However, sometimes it is useful and more efficient to
treat sandboxes for the same robot as having shared state within the same
webpage. In other words, multiple interactive elements on the same webpage that
involve the same robot will automatically re-use an existing connection, so the
camera view would be the same, robot state would be same (not reset as in a new
instance), etc. This feature results in faster access: sandboxes after the first
one can skip the provisioning step of Figure~\ref{fig:overview-stages}, since
the same robot is continuously accessed by the same user.

Finally, docslab has many features typical of a production quality web library:
\begin{itemize}
\item warnings appear when the sandbox timeout is near;
\item all connections are secure; 
\item failed requests are retried with exponential back-offs;
\item debouncing: if a user accidentally presses the ``Teardown'' button, they can undo it within a few seconds and continue, before termination irreversibly starts;
\item style options: code elements can easily be made read-only, the layout of
  UI components (editor, terminal, and camera) can be stacked vertically or
  shown via tabs.
\end{itemize}

\section{Future Work}

There are many directions to grow this project that would be useful for HRI
research and practice. Since the focus is on embedding robot interactions in
documents, docslab naturally fits in educational applications where authors can
alternate between explanations and demonstrations on real robots. Prior studies
suggest that general programming concepts are taught more effectively when
students build on robots \cite{asliu13}.

\bibliographystyle{ACM-Reference-Format}
\bibliography{scldl}

\end{document}